%% file: main.tex
\ifx\XeTeXrevision\undefined\pdfoutput=1\fi
\documentclass[10pt,twocolumn,letterpaper]{article}

\usepackage[pagenumbers]{cvpr}

\input{preamble}

\definecolor{cvprblue}{rgb}{0.21,0.49,0.74}
\usepackage[pagebackref,breaklinks,colorlinks,allcolors=cvprblue]{hyperref}

\title{Learning What Not to See: Saliency-Guided Counterfactual Recomposition\\for Robust Vision-Language-Action Policies}

\author{
Lei Zhao$^{1}$\hspace{0.75em} Yongsheng Zhao$^{1}$\hspace{0.75em} Ji Ge$^{1}$\hspace{0.75em} Han Gao$^{1}$\hspace{0.75em} Gongxin Yao$^{1}$\hspace{0.75em} Deng Liang$^{1}$\\
Huimin Chen$^{1}$\hspace{0.75em} Jiayin Deng$^{1}$\hspace{0.75em} Ze'an Liu$^{1}$\hspace{0.75em} Jingyao Tang$^{1}$\hspace{0.75em} Xuanzhang Wen$^{1}$\hspace{0.75em} Baoping Cheng$^{1,\dagger}$\\[5pt]
{\normalsize $^{1}$China Mobile (Hangzhou) Information Technology Co., Ltd. \quad $^{\dagger}$Corresponding author}\\[3pt]
{\tt\footnotesize \{zhaolei, zhaoyongsheng, geji, gaohan, yaogongxin, liangdeng,}\\
{\tt\footnotesize chenhuimin, dengjiayin, liuzean, tangjingyao, wenxuanzhang, chengbaoping\}@cmhi.chinamobile.com}
}

\begin{document}
\maketitle
\input{fig/teaser}
\input{sec/0_abstract}
\input{sec/1_intro}
\input{sec/2_related}
\input{sec/3_method}
\input{sec/4_experiments}
\input{sec/5_conclusion}
{
    \small
    \bibliographystyle{ieeenat_fullname}
    \bibliography{main}
}

\end{document}

%% file: preamble.tex
\usepackage{cuted}

\usepackage{currfile}

\usepackage{caption}

\usepackage[T1]{fontenc}
\usepackage{amsmath,amssymb}
\usepackage{booktabs}
\usepackage{multirow}
\usepackage{xspace}
\usepackage{tikz}
\usepackage{pifont}
\usetikzlibrary{arrows.meta,positioning,fit,calc,shapes.misc,decorations.pathreplacing}
\usepackage{pgfplots}
\pgfplotsset{compat=1.17}
\usepackage{graphicx}
\usepackage{xcolor}
\newcommand{\method}{SGCR\xspace}
\newcommand{\dmz}{DM0.5\xspace}
\newcommand{\pifive}{$\pi_{0.5}$\xspace}
\newcommand{\groot}{GR00T~N1.5\xspace}

\newcommand{\ci}[2]{\scriptsize{[#1,\,#2]}}

\usepackage{algorithm}
\usepackage{algpseudocode}
\algrenewcommand\algorithmicrequire{\textbf{Input:}}

%% file: fig/teaser.tex
\begin{strip}
\centering
\begin{minipage}[b]{0.655\textwidth}
\centering
\begin{tikzpicture}[
    img/.style={inner sep=0pt, outer sep=0pt},
    ttl/.style={font=\scriptsize\bfseries, anchor=south, inner sep=1.5pt},
    sub/.style={font=\tiny, anchor=north, inner sep=1.5pt, text=black!70},
    badge/.style={font=\tiny\bfseries, fill=white, fill opacity=0.85, text opacity=1, rounded corners=1pt, inner sep=1.5pt},
    flow/.style={-{Stealth[length=4pt]}, line width=0.8pt, black!60},
  ]
  \def\w{0.23\linewidth}
  \def\gap{0.02\linewidth}
  \def\gapd{0.034\linewidth}
  \node[img] (a) at (0,0) {\includegraphics[width=\w]{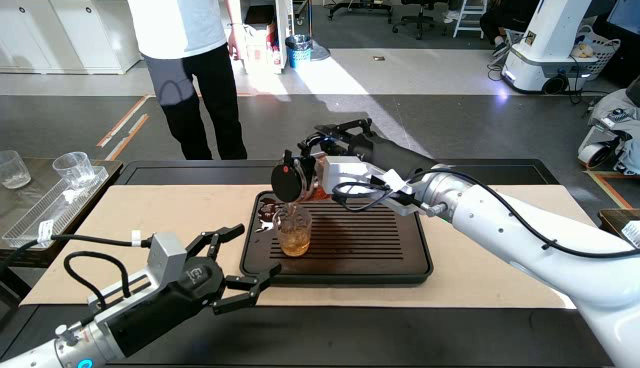}};
  \node[img, right=\gap of a] (b) {\includegraphics[width=\w]{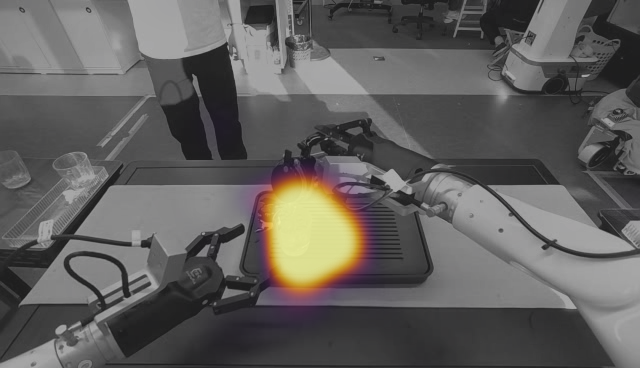}};
  \node[img, right=\gap of b] (c) {\includegraphics[width=\w]{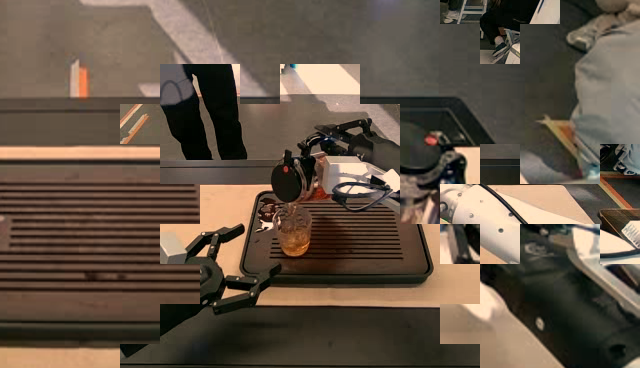}};
  \node[img, right=\gapd of c] (d) {\includegraphics[width=\w]{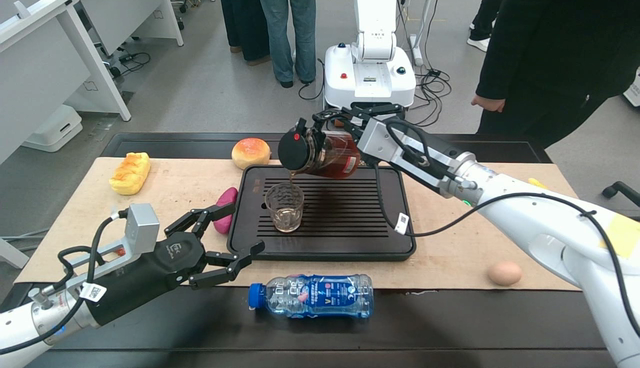}};
  \node[ttl] at (a.north) {(a) Clean demonstration};
  \node[ttl] at (b.north) {(b) Attribution};
  \node[ttl] at (c.north) {(c) Counterfactual};
  \node[ttl] at (d.north) {(d) Unseen scene};
  \node[sub] at (a.south) {observation $o$, action $a$};
  \node[sub] at (b.south) {action-loss attribution};
  \node[sub] at (c.south) {rest replaced and relit};
  \node[sub] at (d.south) {unseen objects on the table};
  \node[badge, anchor=south east] at ([shift={(-2pt,2pt)}]c.south east) {$\pi(\hat o) \rightarrow a$};
  \draw[flow] ([xshift=0.5pt]a.east) -- ([xshift=-0.5pt]b.west);
  \draw[flow] ([xshift=0.5pt]b.east) -- ([xshift=-0.5pt]c.west);
  \draw[black!30, dashed, line width=0.6pt] ($(c.north east)!0.5!(d.north west)+(0,0.25)$) -- ($(c.south east)!0.5!(d.south west)+(0,-0.25)$);
\end{tikzpicture}
\end{minipage}\hfill
\begin{minipage}[b]{0.33\textwidth}
\centering
\begin{tikzpicture}
  \begin{axis}[
      width=0.93\linewidth, height=3.45cm,
      xmin=-2, xmax=93, ymin=-1.0, ymax=3.4,
      ytick={-0.3,1,2,3}, yticklabels={\pifive{} (real), \groot, \pifive, \dmz},
      xtick={10,30,...,90}, xlabel={Success (\%); top: sim., bottom: real},
      tick label style={font=\scriptsize}, label style={font=\scriptsize}, xlabel style={yshift=3pt},
      axis line style={black!40}, tick style={black!40}, axis lines*=left,
      xmajorgrids, grid style={black!10},
      legend style={font=\tiny, draw=none, fill=none, at={(0.5,1.02)}, anchor=south, legend columns=2,
                    /tikz/every even column/.append style={column sep=5pt}},
      legend cell align=left, clip=false]
    \draw[black!18, line width=3.2pt, line cap=round] (axis cs:40.0,3) -- (axis cs:61.5,3);
    \draw[black!18, line width=3.2pt, line cap=round] (axis cs:48.1,2) -- (axis cs:64.0,2);
    \draw[black!18, line width=3.2pt, line cap=round] (axis cs:14.1,1) -- (axis cs:25.3,1);
    \draw[black!18, line width=3.2pt, line cap=round] (axis cs:41.4,-0.3) -- (axis cs:88.0,-0.3);
    \addplot[only marks, mark=*, mark size=2.6pt, black!45] coordinates {(40.0,3) (48.1,2) (14.1,1) (41.4,-0.3)};
    \addplot[only marks, mark=*, mark size=2.8pt, cvprblue] coordinates {(61.5,3) (64.0,2) (25.3,1) (88.0,-0.3)};
    \legend{Fine-tune, $+$\,\method}
    \node[font=\tiny, text=black!55, anchor=east, inner sep=1pt] at (axis cs:37.9,3) {40.0};
    \node[font=\tiny, text=cvprblue, anchor=west, inner sep=1pt] at (axis cs:63.6,3) {61.5\,\,{\fontsize{6.2}{7}\selectfont\bfseries $+$21.5}};
    \node[font=\tiny, text=black!55, anchor=east, inner sep=1pt] at (axis cs:46.0,2) {48.1};
    \node[font=\tiny, text=cvprblue, anchor=west, inner sep=1pt] at (axis cs:66.1,2) {64.0\,\,{\fontsize{6.2}{7}\selectfont\bfseries $+$15.9}};
    \node[font=\tiny, text=black!55, anchor=east, inner sep=1pt] at (axis cs:12.0,1) {14.1};
    \node[font=\tiny, text=cvprblue, anchor=west, inner sep=1pt] at (axis cs:27.4,1) {25.3\,\,{\fontsize{6.2}{7}\selectfont\bfseries $+$11.2}};
    \node[font=\tiny, text=black!55, anchor=east, inner sep=1pt] at (axis cs:39.3,-0.3) {41.4};
    \node[font=\tiny, text=cvprblue, anchor=west, inner sep=1pt] at (axis cs:90.1,-0.3) {88.0};
    \node[font=\fontsize{6.2}{7}\selectfont\bfseries, text=cvprblue, anchor=north, inner sep=1pt] at (axis cs:64.7,-0.3-0.13) {$+$46.6};
    \draw[black!30, dashed, line width=0.5pt] (axis cs:-2,0.35) -- (axis cs:93,0.35);
  \end{axis}
\end{tikzpicture}
\end{minipage}
\captionsetup{hypcap=false}

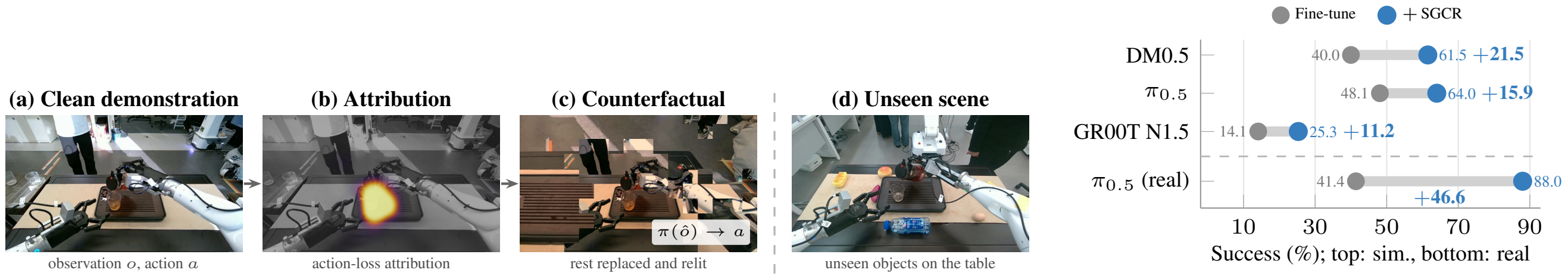
\captionof{figure}{\textbf{Learning what not to see.}
A policy fine-tuned on clean demonstrations (a) is free to depend on any visible content, which breaks when the scene changes (d).
\method keeps the regions that its action-loss attribution marks as relevant (b), replaces the rest with content from other training scenes under a new illumination, and trains the policy to produce the same action (c).
Left: real-robot tea pouring (head camera); (d) is a frame of a closed-loop test with unseen objects on the table (\cref{tab:realcl}).
Right: clean$\rightarrow$randomized success on the 50 RoboTwin~2.0 tasks (top), where \method improves all three VLAs, and \pifive's average closed-loop success on the real robot with unseen objects on the table over five task settings (bottom; \cref{tab:realcl}).}
\captionsetup{hypcap=true}
\label{fig:teaser}
\end{strip}

%% file: sec/0_abstract.tex
\begin{abstract}
Vision-language-action (VLA) policies are fine-tuned on demonstrations recorded in tidy workspaces, yet often fail among clutter, unfamiliar surfaces and changing light.
We argue that this failure is one of \emph{underspecification}: clean demonstrations say little about which visual content the action should ignore, so nothing prevents the policy from depending on it.
We introduce \emph{Saliency-Guided Counterfactual Recomposition} (\method), which imposes the missing invariance through interventions chosen by the policy itself.
The gradient of the action loss, a by-product of the training backward pass, noisily indicates which image regions matter for the current action; \method resamples the content of low-attribution regions from other training scenes, jointly perturbs the illumination, and requires the action to stay unchanged, without segmentation, generative models, simulators, external data or changes at inference.
Trained only on clean demonstrations, \method raises clean-to-randomized success on the 50 RoboTwin~2.0 tasks from 40.0\% to 61.5\% for \dmz, from 48.1\% to 64.0\% for \pifive and from 14.1\% to 25.3\% for \groot with a frozen backbone, outperforming prior saliency- and overlay-based augmentation while maintaining or improving in-distribution success.
On a real robot, it raises the average closed-loop success with unseen objects on the table from 41.4\% to 88.0\% over five task settings, while matching or improving clean success.
Analyses show that attribution-guided placement outperforms random placement, and also an encoder saliency that localizes objects more accurately, and that on \pifive the gains grow with the number of frames the content can come from.
\end{abstract}

%% file: sec/1_intro.tex
\section{Introduction}
\label{sec:intro}

Vision-language-action (VLA) models~\cite{brohan2023rt2,kim2024openvla,black2024pi0,pi2025pi05,dexmal2026dm05} inherit broad visual knowledge from web-scale pre-training and are specialized to a robot and its tasks by fine-tuning on teleoperated demonstrations.
For practical reasons these demonstrations are recorded in tidy, well-lit workspaces, while deployment brings unrelated objects, unfamiliar surfaces and changing illumination.
Whether a policy fine-tuned on clean data survives such shifts is a question of \emph{visual} generalization, and today the answer is largely negative: on the clean-to-randomized protocol of RoboTwin~2.0~\cite{chen2025robotwin2}, a state-of-the-art VLA succeeds in 75\% of clean test episodes but only 40\% of randomized ones.

We argue that the difficulty is a lack of information rather than of capacity.
In a clean demonstration the visible objects take part in the task, so the demonstrations are equally well explained by a policy that attends only to the task-relevant objects and by one that depends on the whole scene.
Fine-tuning has no reason to prefer the former; the problem is \emph{underspecified}~\cite{damour2022underspecification}, and the solution it picks need not be invariant to content it has never seen.
Our diagnosis is consistent with this view: enabling one randomization factor at a time, distractor clutter alone accounts for most of the drop, far more than unseen textures or lighting, and \method, which only teaches invariance, removes most of this cost (25 to 9 points; \cref{sec:exp:factors}).

Invariance that is not identifiable from the data can be imposed by \emph{interventions}: changing the factors that should not matter while keeping the label fixed~\cite{peters2016icp,arjovsky2019irm,ilse2021selecting,veitch2021counterfactual}.
Existing approaches to visuomotor robustness instantiate this idea (\cref{sec:related}). Most are told what to intervene on and with what, through a simulator, segmentation and generative models, or external images, and so fix \emph{a priori}, outside the policy, what is irrelevant. Prior saliency-guided methods derive the regions from encoder saliency or the policy's sensitivity, but blend in external images or perturb pixel values. Generic image augmentation perturbs whole images uniformly, task objects included, and never introduces new scene content.

We observe that the policy being trained already carries a cheap, if noisy, signal of which regions matter for its action: the gradient of its action loss with respect to its visual input or visual tokens, which the training backward pass yields at negligible extra cost.
\method turns this signal, the policy's action-loss attribution, into interventions (\cref{fig:teaser,fig:method}).
Regions with low attribution are resampled with content drawn from other training scenes, all camera views are jointly relit, and the policy is trained to produce the \emph{unchanged} action on the resulting counterfactual observation.
Because both the relevance estimate and the intervention content come from the policy and its training data, \method requires no segmentation, generative models, external images or simulator; it adds no parameters and no inference cost.

We evaluate \method on three VLA architectures, \dmz~\cite{dexmal2026dm05}, \pifive~\cite{pi2025pi05} and \groot~\cite{bjorck2025gr00t,nvidia2025gr00tn15}, trained only on clean demonstrations and tested on unseen clutter, textures, lighting and table heights.
\method improves clean-to-randomized success by 21.5 points on \dmz, by 15.9 points on \pifive and by 11.2 points on \groot, even when the vision-language backbone is frozen, improves or preserves in-distribution success, and outperforms prior overlay- and saliency-based augmentation~\cite{hansen2021soda,zhuang2024robosaga} re-implemented in the same training loop.
On real-robot data, \method makes \pifive about 3$\times$ less sensitive to replacing low-attribution regions while its response to high-attribution regions changes little.
In paired closed-loop trials, with pick-and-place tested on two target objects, it raises the average success with unseen objects added to the table from 41.4\% to 88.0\% over the five task settings, while matching or improving clean success (\cref{tab:realcl}).

Our contributions are:
\begin{itemize}
  \item A diagnosis of the clean-to-randomized failure of fine-tuned VLAs as underspecification with respect to task-irrelevant content, supported by a factor-wise analysis.
  \item \method, a fine-tuning method that places content and appearance interventions on regions of low action-loss attribution, computed by the policy itself, and needs only the policy and its training data, with no added parameters or inference cost.
  \item Consistent gains on three VLAs and on a real robot, with an analysis of \method's components: attribution-guided placement outperforms random placement and also placement by an encoder saliency, although the latter localizes objects more accurately; gains increase with the number of source frames.
\end{itemize}

%% file: sec/2_related.tex
\section{Related Work}
\label{sec:related}

\paragraph{Vision-language-action models.}
VLAs fine-tune a pre-trained vision-language backbone with an action decoder on robot demonstrations~\cite{brohan2023rt2,kim2024openvla,kim2025oft,black2024pi0,pi2025pi05,bjorck2025gr00t,liu2025rdt,dexmal2026dm05}, yet remain brittle to visual perturbations of the workspace~\cite{xie2024decomposing,pumacay2024colosseum,chen2025robotwin2,fei2025liberoplus,sedlacek2025realm}.
StableVLA~\cite{fu2026stablevla} replaces the vision-language projector with an information-bottleneck adapter against image corruptions such as sensor noise and blur; we target task-irrelevant scene content without changing the architecture, so the two are potentially complementary.

\paragraph{Invariance, interventions and underspecification.}
When training data admit many equally good predictors, empirical risk minimization picks one arbitrarily along the unconstrained directions~\cite{damour2022underspecification}, which may exploit shortcuts~\cite{geirhos2020shortcut}; in imitation learning this appears as causal confusion~\cite{dehaan2019causal}.
Invariant prediction~\cite{peters2016icp,arjovsky2019irm} and counterfactual invariance~\cite{veitch2021counterfactual} constrain predictors to be insensitive to non-causal factors, and data augmentation simulates interventions on them~\cite{ilse2021selecting,kaushik2020cad}.
All of these require knowing, or observing variation in, the factors to be ignored; clean demonstrations provide neither, so \method estimates them from the policy's attribution and simulates the variation.

\paragraph{Visual robustness of visuomotor policies.}
Domain randomization~\cite{tobin2017domain} requires a simulator at training time; generic augmentation~\cite{laskin2020rad,kostrikov2021drq,devries2017cutout,yun2019cutmix} perturbs whole images, and overlay methods blend in external images~\cite{hansen2021soda,hansen2021svea}.
Semantic augmentation re-renders backgrounds or objects with green screens~\cite{teoh2024greenaug}, segmentation and generative in-painting~\cite{yu2023rosie,chen2023genaug,mandi2022cacti,yuan2025roboengine}, or simulated counterfactual object layouts~\cite{ameperosa2025rocoda}; RoboAug~\cite{wang2026roboaug} adds a loss steering attention to an annotated bounding box; run-time methods in-paint distractors at every step~\cite{hancock2025byovla,song2026cgvd}.
All need resources beyond the demonstrations and decide outside the policy what is irrelevant; \method lets the policy decide, per region and state, from its training data alone.

\paragraph{Saliency-guided augmentation.}
In image classification, saliency protects discriminative regions during mixing~\cite{gong2021keepaugment,uddin2021saliencymix,kim2020puzzlemix}; in visual RL, SGQN~\cite{bertoin2022sgqn} regularizes a Q-network with its own attribution maps, and TLDA~\cite{yuan2022tlda} strongly augments only the pixels to which the policy is least sensitive under a task-aware Lipschitz constant.
Closest to ours, RoboSaGA~\cite{zhuang2024robosaga} softly blends pixels of low FullGrad~\cite{srinivas2019fullgrad} encoder saliency with external background images when training behavior-cloning policies from scratch.
\method instead defines relevance by the \emph{action-loss} attribution, conditioned on instruction, state and the other views, and fills regions with content resampled from the training data plus a shared multi-view appearance change.

%% file: sec/3_method.tex
\section{Method}
\label{sec:method}

\input{fig/overview}

\subsection{Problem Setting}
\label{sec:method:setting}
A VLA policy $\pi_\theta$ maps an observation $o=(\{x^c\}_{c=1}^{C}, \ell, s)$, with images $x^c$ from $C$ cameras, a language instruction $\ell$ and the proprioceptive state $s$, to a chunk of future actions $a\in\mathbb{R}^{H\times D}$.
We consider policies trained with conditional flow matching~\cite{lipman2023flow,black2024pi0}, where an action expert predicts the velocity of a noisy chunk $a_t=t\epsilon+(1-t)a$:
\begin{equation}
  \mathcal{L}(o,a)=\mathbb{E}_{t,\epsilon}\big\|v_\theta(a_t,t\mid o)-(\epsilon-a)\big\|^2 ;
  \label{eq:fm}
\end{equation}
nothing below depends on this choice beyond differentiability.
Fine-tuning data $\mathcal{D}=\{(o,a)\}$ come from clean scenes only.
We assume no simulator, no randomized data, no segmentation and no image source other than $\mathcal{D}$.

\paragraph{Invariance as an intervention objective.}
For an observation $o$, let $R(o)$ denote the image regions on which the correct action depends (the manipulated objects, the targets, the grippers), and $\bar R(o)$ its complement.
The policy we want is invariant to interventions on $\bar R$: for content $u$ and global appearance changes $g$ drawn from the variability met at deployment,
\begin{equation}
  \pi_\theta\big(\cdot\mid g\circ\mathrm{do}(x_{\bar R}{:=}u)\big)=\pi_\theta(\cdot\mid o).
  \label{eq:invariance}
\end{equation}
Clean data do not identify this property, because $x_{\bar R}$ never varies independently of the action, and a policy fitted to $\mathcal{D}$ is free to depend on it.
Following the view of augmentation as simulated intervention~\cite{ilse2021selecting}, we encourage \cref{eq:invariance} by training on counterfactual observations $\hat o=g\circ\mathrm{do}(x_{\bar R}{:=}u)$ with the original action.
Doing so requires answers to three questions that we answer from the policy and its data alone: \emph{where} to intervene ($\bar R$, \cref{sec:method:saliency}), \emph{with what} ($u$ and $g$, \cref{sec:method:recompose}), and \emph{how} to combine the counterfactual and clean objectives (\cref{sec:method:objective}); \cref{fig:method} gives an overview.

\subsection{Where: Action-Loss Attribution}
\label{sec:method:saliency}
We estimate $R(o)$ from the sensitivity of the action loss to the visual input.
Let $z^c_i$ be the $i$-th visual element of camera $c$, either a token at a chosen interface of the network or the pixels of the image patch that forms it.
We score it by the magnitude of the first-order estimate of the change in the loss when it is set to zero,
\begin{equation}
  S^c_i=\Big|\Big\langle \frac{\partial\mathcal{L}}{\partial z^c_i},\, z^c_i\Big\rangle\Big| ,
  \label{eq:saliency}
\end{equation}
\ie gradient$\times$input attribution~\cite{shrikumar2017deeplift,simonyan2014saliency} of the action loss, summed over the pixels of a patch at the pixel level.
The gradient is a by-product of the backward pass of the clean loss, so the attribution adds no forward or backward pass.
Unlike attribution of a class label or of encoder features~\cite{zhuang2024robosaga}, $S$ is computed through the action expert and is thus conditioned on the instruction, the proprioception and the other views, so it can change with the phase of a task.
It is not a direct measure of what the action depends on.
For the squared loss of \cref{eq:fm}, with the residual $r=v_\theta-(\epsilon-a)$ and the velocity Jacobian $J_i=\partial v_\theta/\partial z_i$, we have $S_i=2\,|r^\top J_i z_i|$: the sensitivity of the predicted velocity read along the direction of the residual.
Since the masks below use only per-image ranks, the size of $r$ does not matter (as long as $r\neq0$), but its direction does: for $r$ isotropic and independent of $J_i$, $\mathbb{E}[S_i^2]\propto\|J_i z_i\|^2$, whereas in general $S$ is a noisy proxy that depends on the state of training.
We use it as a low-cost heuristic for choosing where to intervene, tolerate its errors instead of refining it (below and \cref{sec:method:objective}), and examine it empirically in \cref{sec:exp:analysis}.

\paragraph{Stochastic relevance masks.}
On the token grid of each image we smooth $S^c$, convert it to per-image ranks $\rho^c_i\in[0,1]$, and draw a threshold $q\sim\mathcal{U}(q_\text{lo},q_\text{hi})$.
Elements with $\rho^c_i\geq q$ are kept as relevant, dilated by one element to leave a safety margin, and the complement forms the intervention mask $m^c$, which is upsampled and softened at pixel resolution.
Randomizing $q$ exposes the policy to interventions of varying extent, and the margin protects the periphery of the regions kept as relevant.

\subsection{With What: Content Interventions}
\label{sec:method:recompose}
The content $u$ placed in $\bar R$ should be diverse, realistic and irrelevant to the current action.
We form it from three sources that need no data beyond $\mathcal{D}$: the same camera's view of another training frame, which places real objects and arm configurations at plausible positions; a strongly zoomed crop of another training frame, which reads as an unfamiliar texture; and a procedurally generated smooth color field.
Each image receives $\tilde{x}^c=m^c\odot u^c+(1-m^c)\odot x^c$.
The source scenes come from a per-device memory of recently seen training frames, in the spirit of memory banks in contrastive learning~\cite{he2020moco}, which decouples their diversity from the batch size; the other samples of the batch can serve instead (\cref{sec:exp:ablation}).
All cameras of a recomposed sample are then relit by one random global transformation shared by all views, as a change of illumination would be: $\hat{x}^c=\mathrm{clip}(g\odot\tilde{x}^c)$, where $g\in\mathbb{R}^3$ is a random per-channel color gain multiplied by a random global brightness factor.
Pasted content comes from a different scene and occupies regions that the current action is estimated not to depend on, so it is irrelevant to the action only to the extent that this estimate is right.
Even then, a pasted object could matter physically, \eg as an obstacle, so the interventions are only approximately label-preserving; \cref{sec:exp:analysis} measures how often they cover what the action needs.

\subsection{How: Training Objective}
\label{sec:method:objective}
The counterfactual $\hat{o}=(\{\hat{x}^c\},\ell,s)$ keeps the instruction, the state and the action target of the clean sample, and the policy minimizes
\begin{equation}
  \mathcal{L}_\text{\method}=(1-\lambda)\,\mathcal{L}(o,a)+\lambda\,\mathcal{L}(\hat{o},a),
  \label{eq:total}
\end{equation}
with independent noise and time draws for the two terms.
The clean term anchors the policy on the true observation distribution. An occasional attribution error, \ie a relevant region wrongly intervened on, affects one counterfactual and is diluted by the clean term, whereas a region of consistently low attribution is resampled across many steps with many different contents. An error that recurs across steps, however, is not corrected.
The two passes through the same network (\cref{fig:method}) run sequentially and accumulate gradients, so their activations are not held at the same time; at a fixed number of forward-backward passes per step, \method trades half of the clean samples for counterfactual ones.
\Cref{alg:sgcr} summarizes one step.

\begin{algorithm}[t]
\caption{One \method training step}
\label{alg:sgcr}
\begin{algorithmic}[1]
\Require batch $\{(o_b,a_b)\}_{b=1}^{B}$, policy $\pi_\theta$, weight $\lambda$, memory bank $\mathcal{U}$
\State $\mathcal{L}_\text{cl}\gets\frac1B\sum_b\mathcal{L}(o_b,a_b)$; backward $(1{-}\lambda)\mathcal{L}_\text{cl}$
\State $S\gets|\langle\partial\mathcal{L}_\text{cl}/\partial z, z\rangle|$ \Comment{by-product}
\For{each sample $b$} \Comment{masks w.p.\ 0.9, else $m{=}0$}
  \State draw relighting $g_b$ \Comment{w.p.\ 0.8, else $g_b{=}1$}
  \For{each camera $c$}
    \State $m^c_b\gets$ stochastic low-relevance mask of $S^c_b$
    \State $u^c_b\gets$ content from $\mathcal{U}$ (scene\,/\,zoom\,/\,field)
    \State $\hat{x}^c_b\gets\mathrm{clip}\big(g_b\odot(m^c_b\odot u^c_b+(1-m^c_b)\odot x^c_b)\big)$
  \EndFor
\EndFor
\State $\mathcal{L}_\text{cf}\gets\frac1B\sum_b\mathcal{L}(\hat{o}_b,a_b)$; backward $\lambda\mathcal{L}_\text{cf}$
\State optimizer step; add $\{x_b\}$ to $\mathcal{U}$
\end{algorithmic}
\end{algorithm}

\paragraph{Implementation.}
All models and tasks share the intervention hyper-parameters, with $(q_\text{lo},q_\text{hi})=(0.4,0.8)$, so that 20--60\% of each image is kept as relevant before dilation, and $\lambda=0.5$ for \dmz and \pifive ($\lambda=1/3$ for \groot).
\method only requires the policy to be differentiable with respect to its visual input; the attribution is read at an interface chosen per architecture (\cref{sec:exp:setup}).

%% file: fig/overview.tex
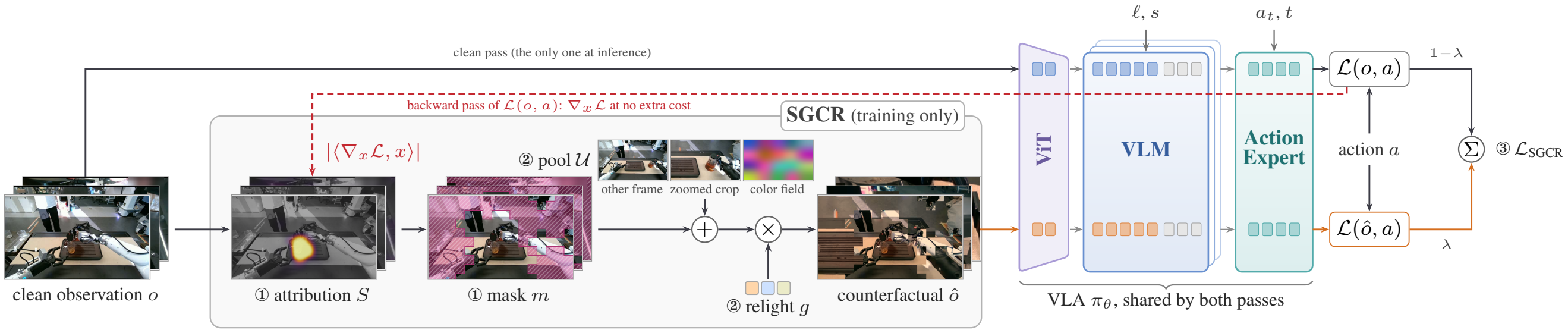
\begin{figure*}[t]
\centering
\definecolor{cCl}{RGB}{60,60,70}
\definecolor{cCf}{RGB}{214,110,30}
\definecolor{cGr}{RGB}{196,40,48}
\definecolor{cTok}{RGB}{88,128,190}
\definecolor{cAct}{RGB}{70,150,100}
\definecolor{cVit}{RGB}{132,112,196}
\definecolor{cVlm}{RGB}{66,116,196}
\definecolor{cAe}{RGB}{40,150,150}
\resizebox{\linewidth}{!}{%
\begin{tikzpicture}[x=1cm, y=1cm, font=\scriptsize, >={Stealth[length=3.2pt]},
    card/.style={anchor=south west, inner sep=0.35pt, outer sep=0pt, fill=white, draw=black!40, line width=0.3pt},
    lab/.style={font=\scriptsize, align=center, text=black!85, anchor=north, inner sep=1pt},
    sub/.style={draw=black!45, fill=black!4, rounded corners=2.5pt, line width=0.5pt},
    tok/.style={minimum size=0.15cm, inner sep=0pt, draw=black!45, line width=0.25pt},
    tok4/.style={minimum width=0.13cm, minimum height=0.17cm, inner sep=0pt, rounded corners=0.6pt, line width=0.25pt},
    op/.style={circle, draw=black!60, fill=white, inner sep=0pt, minimum size=0.34cm, font=\footnotesize, line width=0.5pt},
    loss/.style={draw=black!50, fill=white, rounded corners=2pt, inner sep=2.5pt, font=\footnotesize},
    fw/.style={->, line width=0.65pt, cCl},
    cf/.style={->, line width=0.65pt, cCf},
    gr/.style={->, line width=0.75pt, cGr, dash pattern=on 2.4pt off 1.4pt}]
  \def\yT{3.4}
  \def\yB{1.28}
  \def\yG{3.07}

  \draw[rounded corners=4pt, fill=black!2.5, draw=black!30, line width=0.5pt] (2.72,-0.02) rectangle (12.92,2.78);
  \node[anchor=east, font=\footnotesize\bfseries, text=black!75, fill=white, draw=black!30, line width=0.5pt, rounded corners=2pt, inner sep=2pt] at (12.7,2.78) {\method\ {\normalfont\scriptsize(training only)}};

  \node[card] at (0.24,0.86) {\includegraphics[width=1.9cm]{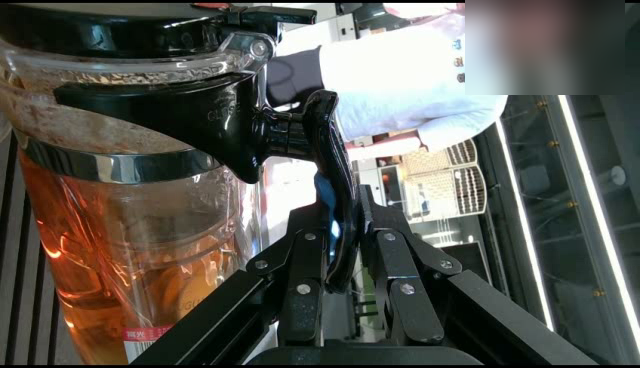}};
  \node[card] at (0.12,0.74) {\includegraphics[width=1.9cm]{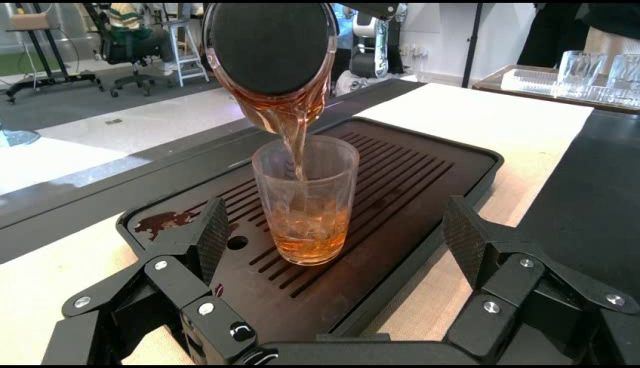}};
  \node[card] at (0,0.62) {\includegraphics[width=1.9cm]{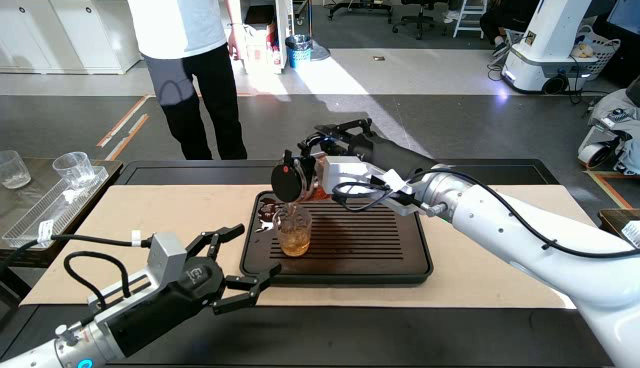}};
  \node[lab] at (1.07,0.55) {clean observation $o$};
  \draw[fw] (2.25,1.28) -- (2.98,1.28);

  \node[card] at (3.24,0.86) {\includegraphics[width=1.9cm]{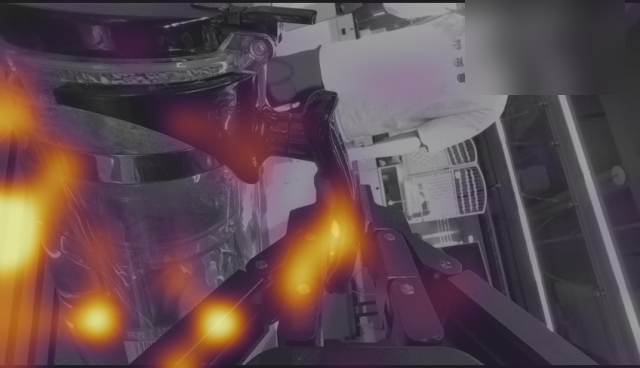}};
  \node[card] at (3.12,0.74) {\includegraphics[width=1.9cm]{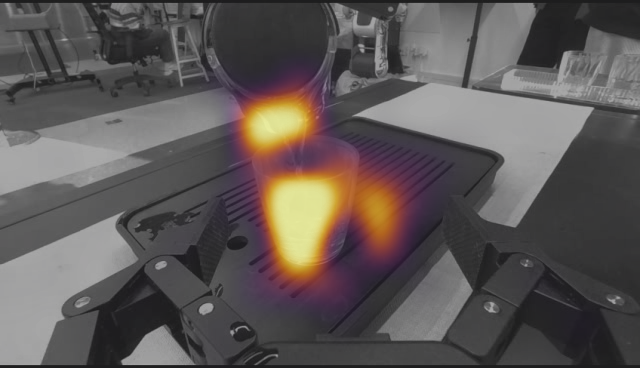}};
  \node[card] at (3.0,0.62) {\includegraphics[width=1.9cm]{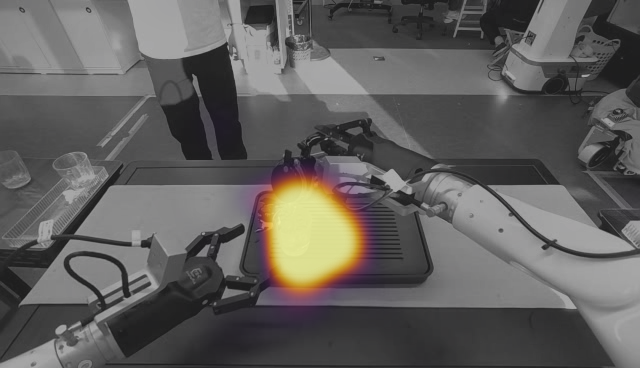}};
  \node[lab] at (4.07,0.55) {\ding{172} attribution $S$};
  \draw[fw] (5.25,1.28) -- (5.58,1.28);
  \node[card] at (5.84,0.86) {\includegraphics[width=1.9cm]{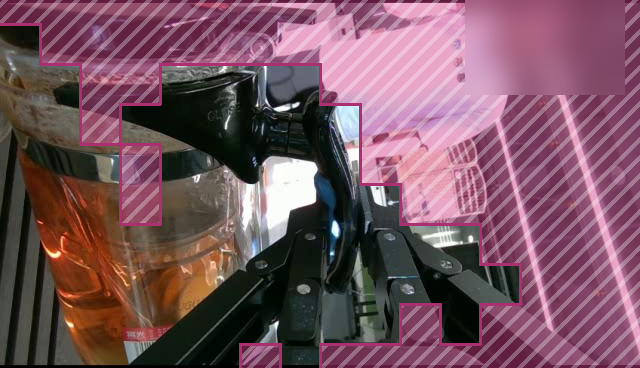}};
  \node[card] at (5.72,0.74) {\includegraphics[width=1.9cm]{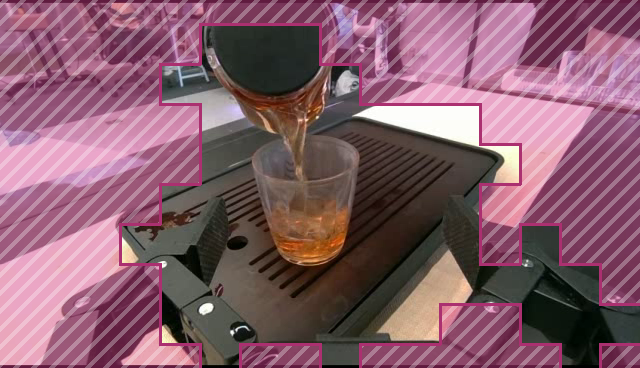}};
  \node[card] at (5.6,0.62) {\includegraphics[width=1.9cm]{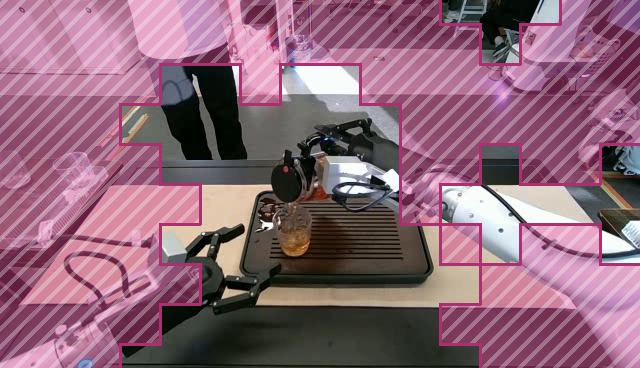}};
  \node[lab] at (6.67,0.55) {\ding{172} mask $m$};

  \node[op] (plus) at (9.26,\yB) {$+$};
  \node[op] (times) at (10.1,\yB) {$\times$};
  \draw[fw] (7.85,\yB) -- (plus.west);
  \draw[fw] (plus.east) -- (times.west);
  \node[card] at (7.85,1.92) {\includegraphics[width=0.9cm]{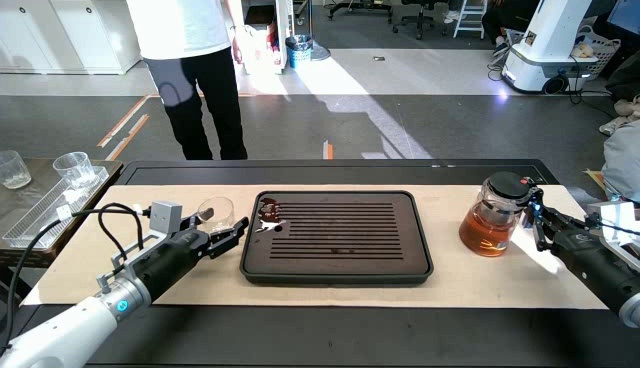}};
  \node[font=\tiny, text=black!70, anchor=north, inner sep=0.5pt] at (8.30,1.9) {other frame};
  \node[card] at (8.81,1.92) {\includegraphics[width=0.9cm]{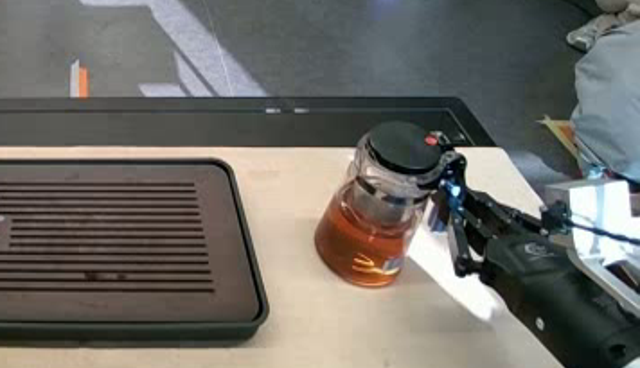}};
  \node[font=\tiny, text=black!70, anchor=north, inner sep=0.5pt] at (9.26,1.9) {zoomed crop};
  \node[card] at (9.77,1.92) {\includegraphics[width=0.9cm]{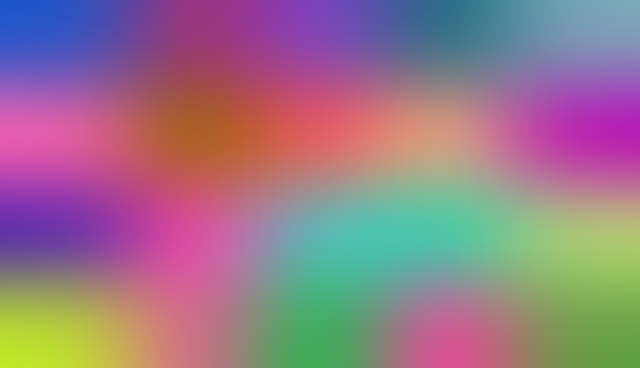}};
  \node[font=\tiny, text=black!70, anchor=north, inner sep=0.5pt] at (10.22,1.9) {color field};
  \node[font=\scriptsize, text=black!85, anchor=east, inner sep=1pt] at (7.8,2.18) {\ding{173} pool $\mathcal{U}$};
  \draw[fw] (9.26,1.68) -- (plus.north);
  \foreach \k/\c in {0/{255,214,170}, 1/{205,225,255}, 2/{235,235,200}} {
    \definecolor{sw}{RGB}{\c}\fill[sw, draw=black!35, rounded corners=0.8pt] ({9.8+\k*0.21},0.42) rectangle ++(0.17,0.17);
  }
  \draw[fw] (10.1,0.62) -- (times.south);
  \node[lab] at (10.1,0.4) {\ding{173} relight $g$};

  \begin{scope}[xshift=8mm]
  \node[card] at (10.19,0.86) {\includegraphics[width=1.9cm]{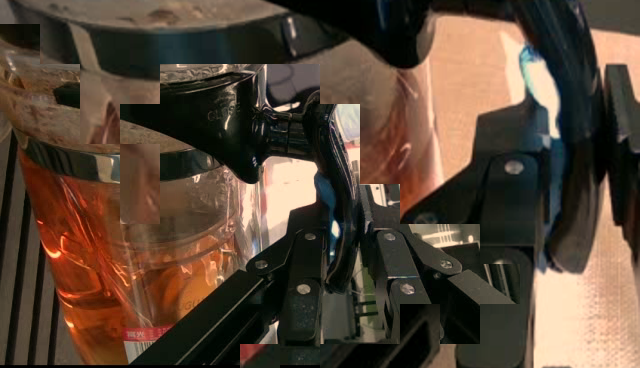}};
  \node[card] at (10.07,0.74) {\includegraphics[width=1.9cm]{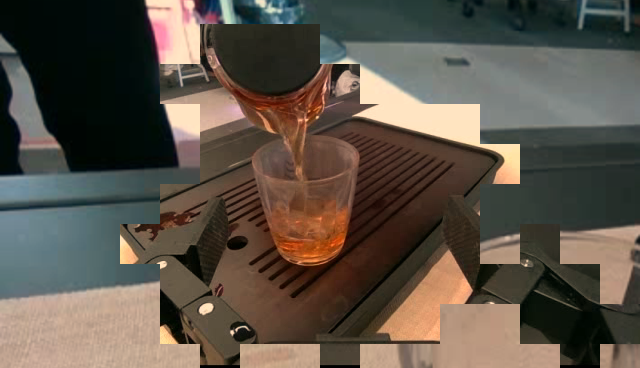}};
  \node[card] at (9.95,0.62) {\includegraphics[width=1.9cm]{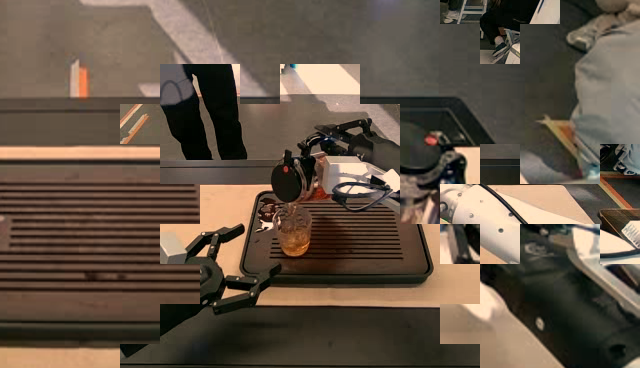}};
  \draw[fw] (times.east) -- (9.93,\yB);
  \node[lab] at (11.02,0.55) {counterfactual $\hat o$};

  \fill[cVit!12] (12.62,0.72) -- (13.27,0.92) -- (13.27,3.55) -- (12.62,3.75) -- cycle;
  \draw[cVit!70, line width=0.6pt, rounded corners=1.5pt] (12.62,0.72) -- (13.27,0.92) -- (13.27,3.55) -- (12.62,3.75) -- cycle;
  \node[font=\footnotesize\bfseries, text=cVit!80!black, rotate=90] at (12.945,2.34) {ViT};
  \foreach \d/\o in {0.16/35, 0.08/60} {
    \draw[cVlm!\o, fill=white, line width=0.45pt, rounded corners=2.5pt] ({13.47+\d},{0.72+\d}) rectangle ({15.12+\d},{3.62+\d});
  }
  \draw[cVlm!80, line width=0.6pt, rounded corners=2.5pt, top color=cVlm!5, bottom color=cVlm!16] (13.47,0.72) rectangle (15.12,3.62);
  \node[font=\footnotesize\bfseries, text=cVlm!80!black] at (14.295,2.34) {VLM};
  \draw[cAe!80, line width=0.6pt, rounded corners=2.5pt, top color=cAe!5, bottom color=cAe!16] (15.48,0.72) rectangle (16.5,3.62);
  \node[font=\footnotesize\bfseries, text=cAe!75!black, align=center] at (15.99,2.34) {Action\\[-2pt]Expert};
  \foreach \y/\c in {\yT/cVlm, \yB/cCf} {
    \foreach \k in {0,1} { \node[tok4, fill=\c!45, draw=\c!80] at ({12.86+\k*0.17},\y) {}; }
    \foreach \k in {0,...,4} { \node[tok4, fill=\c!45, draw=\c!80] at ({13.66+\k*0.18},\y) {}; }
    \foreach \k in {0,...,2} { \node[tok4, fill=black!10, draw=black!35] at ({14.6+\k*0.18},\y) {}; }
    \foreach \k in {0,...,3} { \node[tok4, fill=cAe!40, draw=cAe!80] at ({15.72+\k*0.18},\y) {}; }
    \draw[->, line width=0.5pt, black!45] (13.29,\y) -- (13.46,\y);
    \draw[->, line width=0.5pt, black!45] (15.28,\y) -- (15.47,\y);
  }
  \draw[decorate, decoration={brace, mirror, amplitude=3pt}, black!50, line width=0.5pt] (12.62,0.6) -- (16.5,0.6);
  \node[lab] at (14.56,0.48) {VLA $\pi_\theta$, shared by both passes};
  \node[font=\scriptsize, text=black!75, anchor=south] (ins) at (14.295,3.92) {$\ell$, $s$};
  \draw[->, line width=0.5pt, black!55] (ins.south) -- (14.295,3.63);
  \node[font=\scriptsize, text=black!75, anchor=south] (noi) at (15.99,3.92) {$a_t$, $t$};
  \draw[->, line width=0.5pt, black!55] (noi.south) -- (15.99,3.63);

  \draw[cf] (12.1,\yB) -- (12.62,\yB);

  \node[loss] (l1) at (17.25,\yT) {$\mathcal{L}(o,a)$};
  \node[loss, draw=cCf] (l2) at (17.25,\yB) {$\mathcal{L}(\hat o,a)$};
  \draw[fw] (16.5,\yT) -- (l1.west);
  \draw[cf] (16.5,\yB) -- (l2.west);
  \node[font=\scriptsize, text=black!80] (act) at (17.25,2.34) {action $a$};
  \draw[fw] (act.north) -- (l1.south);
  \draw[fw] (act.south) -- (l2.north);
  \node[op] (sum) at (18.6,2.34) {$\Sigma$};
  \draw[fw] (l1.east) -| node[pos=0.3, above, font=\tiny, text=black!75] {$1{-}\lambda$} (sum.north);
  \draw[cf] (l2.east) -| node[pos=0.3, below, font=\tiny, text=black!75] {$\lambda$} (sum.south);
  \node[font=\scriptsize, text=black!85, anchor=west, align=left] at (18.8,2.34) {\ding{174}\,$\mathcal{L}_\text{\method}$};

  \end{scope}
  \draw[fw] (1.07,1.97) |- node[pos=0.75, above, font=\tiny, text=black!70] {clean pass (the only one at inference)} (13.42,\yT);

  \draw[gr] (17.75,{\yT-0.24}) |- (4.07,\yG) -- (4.07,1.98);
  \node[font=\tiny, text=cGr, anchor=north, inner sep=1pt] at (7.2,{\yG-0.03}) {backward pass of $\mathcal{L}(o,a)$: $\nabla_{x}\mathcal{L}$ at no extra cost};
  \node[font=\scriptsize, text=cGr, anchor=west] at (4.12,2.3) {$|\langle\nabla_{x}\mathcal{L},x\rangle|$};
\end{tikzpicture}}
\vspace{-2mm}
\caption{\textbf{Overview of \method.}
Each training sample takes two passes through the same VLA.
\ding{172}~The backward pass of the clean action loss already yields the gradient at the visual input; gradient times input gives an attribution $S$ for every camera, and a random fraction of its lowest regions, with a margin, forms the intervention mask $m$ (hatched).
\ding{173}~Masked regions receive content $u$ from a pool $\mathcal U$ of other training frames (another frame, a zoomed crop of one, or a smooth color field), and all cameras are relit by one shared color and brightness change $g$.
\ding{174}~The counterfactual $\hat o$ is trained towards the unchanged action $a$, alongside the clean loss.}
\label{fig:method}
\end{figure*}

%% file: sec/4_experiments.tex
\section{Experiments}
\label{sec:exp}

We evaluate the gains across architectures and the shifts they address (\cref{sec:exp:main}), their causes (\cref{sec:exp:ablation,sec:exp:analysis}) and real-robot experiments (\cref{sec:exp:real}).

\subsection{Setup}
\label{sec:exp:setup}

\paragraph{Benchmark.}
\emph{RoboTwin~2.0}~\cite{chen2025robotwin2}: 50 bimanual tasks with a head and two wrist cameras.
A single multi-task policy is trained on the clean demonstrations only (50 per task) and evaluated in randomized scenes that combine clutter, unseen textures, random lighting and table-height changes (\emph{clean$\rightarrow$randomized}), and, for diagnosis, in clean scenes and with one factor at a time; the benchmark's randomized demonstrations, textures and object libraries are never used for training.

\paragraph{Models.}
We fine-tune \dmz~\cite{dexmal2026dm05} and \pifive~\cite{pi2025pi05} with all parameters, and \groot~\cite{bjorck2025gr00t,nvidia2025gr00tn15} with its vision-language backbone frozen, from the released checkpoints with the official recipes; \pifive's built-in augmentation is applied before \method.
Attribution is read at the vision-language projector for \dmz, at the pixels for \pifive and at the frozen projector output for \groot.

\paragraph{Baselines.}
We compare \method with standard fine-tuning of each model, trained for the same number of steps as \method.
For \dmz, which trains without augmentation, we also add \pifive's standard augmentation pipeline.
\emph{Random Overlay}~\cite{hansen2021soda,hansen2021svea} and \emph{RoboSaGA}~\cite{zhuang2024robosaga} are re-implemented on \pifive inside \method's training step, so that only the second view differs: Random Overlay blends each image with an external image, $x'=0.5x+0.5e$; RoboSaGA uses FullGrad~\cite{srinivas2019fullgrad} saliency of the SigLIP encoder, normalized to $[0,1]$, as a soft mask, $x'=Mx+(1-M)e$; both use frames of an unrelated real-robot dataset as $e$.

\paragraph{Statistics.}
All methods are evaluated on the same scene seeds; $\Delta$ denotes paired differences with 95\% bootstrap confidence intervals over episodes within each task.
They reflect evaluation uncertainty only: except for \dmz + \method (three seeds), each result comes from one training run.
There is no separate validation benchmark: the training length and the attribution interface were selected on this protocol, and the variants in \cref{tab:design} (top) suggest that the remaining intervention choices matter little.

\subsection{Main Results}
\label{sec:exp:main}

\begin{table}[t]
\centering
\caption{\textbf{Clean$\rightarrow$randomized success (\%) on RoboTwin~2.0} (50 tasks, clean demonstrations only).
Clean: in-distribution success.
Each method is applied to fine-tuning on its own, not in combination with the others; $\Delta$: paired difference to fine-tuning on the same episodes, with 95\% CI.}
\label{tab:main}
\setlength{\tabcolsep}{3pt}
\resizebox{\linewidth}{!}{%
\begin{tabular}{@{}llccl@{}}
\toprule
Model & Training & Clean & Rand. & $\Delta$ \\
\midrule
\multirow{2}{*}{\groot} & Fine-tune (frozen VLM) & 43.3 & 14.1 & -- \\
 & + \method & \textbf{48.4} & \textbf{25.3} & \textbf{+11.2} \ci{9.5}{13.0} \\
\midrule
\multirow{2}{*}{\dmz} & Fine-tune & 75.0 & 40.0 & -- \\
 & + \method & \textbf{79.8} & \textbf{61.5} & \textbf{+21.5} \ci{19.4}{23.6} \\
\midrule
\multirow{4}{*}{\pifive} & Fine-tune & 73.4 & 48.1 & -- \\
 & + Random Overlay~\cite{hansen2021soda} & 74.4 & 54.1 & +6.0 \ci{2.6}{9.6} \\
 & + RoboSaGA~\cite{zhuang2024robosaga} & 65.0 & 30.7 & $-$17.4 \ci{$-$21.1}{$-$14.0} \\
 & + \method & 74.1 & \textbf{64.0} & \textbf{+15.9} \ci{12.5}{19.3} \\
\bottomrule
\end{tabular}}
\end{table}

\Cref{tab:main} summarizes the results on RoboTwin~2.0.
\groot's recipe fine-tunes only the action head on a frozen vision-language backbone, which reaches only 14.1\% under randomization; \method raises it to 25.3\% and in-distribution success from 43.3\% to 48.4\%.
Since the visual features cannot change, this gain must come from how the action head reads them.
On \dmz, with all parameters trained, \method raises success from 40.0\% to 61.5\% and in-distribution success from 75.0\% to 79.8\%; it varies by 1.8 points (standard deviation) across three training seeds, and in a separate evaluation, standard augmentation gains 8.5 points against 23.4 for \method.

On \pifive, which already trains with standard augmentation, \method improves success from 48.1\% to 64.0\%, again without loss on clean scenes (74.1\% \vs 73.4\%).
Fine-tuning with twice the clean samples per step, \ie the same number of forward-backward passes as \method (``compute-matched''), reaches 51.8\% under randomization (+3.7, CI [0.5, 6.9]) and 76.3\% on clean scenes; \method remains 12.2 points above it under randomization.
The improvement is broad: \method improves 41, 48 and 39 of the 50 tasks and degrades 7, 0 and 8 on \groot, \dmz and \pifive (point estimates).
For reference, the RoboTwin~2.0 leaderboard reports 46.0\% for \pifive trained with the official code under the same protocol.

\paragraph{Comparison with prior augmentation.}
Under identical data, steps, batch and loss, Random Overlay improves over fine-tuning by 6.0 points but stays 9.9 points below \method.
RoboSaGA \emph{reduces} success by 17.4 points, and also on clean scenes (65.0\% \vs 73.4\%); with the saliency clipping, squaring and warm-up of its official code it falls further, to 16.2\%.
Random Overlay perturbs every pixel, task objects included, at half intensity, and RoboSaGA's soft mask blends task-relevant pixels whenever their normalized saliency is below one.
Replacing \method's attribution by RoboSaGA's encoder FullGrad costs 7.0 points (\cref{tab:design}), so the intervention design accounts for most of the difference to RoboSaGA, and the action-loss attribution adds to it.

\paragraph{Which shifts are addressed?}
\label{sec:exp:factors}
\Cref{tab:factors} enables one randomization factor at a time on \dmz.
For the fine-tuned model, clutter alone costs 25 points, more than texture, table height and lighting combined; \method reduces this cost to 9, changes the texture cost little (7 to 5) and leaves the cost of table height, a geometric shift that no image-space intervention emulates, unchanged.
Lighting costs both models little; relighting helps only in combination with content interventions (\cref{sec:exp:ablation}).
Clutter can also occlude or obstruct; that a method which only teaches invariance removes most of its cost suggests that much of it is sensitivity to content that clean data never showed to be irrelevant, as the underspecification view of \cref{sec:intro} predicts.

\begin{table}[t]
\centering
\caption{\textbf{Single-factor diagnosis} (\dmz). Each column enables one randomization factor; ``cost'' is the drop relative to clean scenes.}
\label{tab:factors}
\setlength{\tabcolsep}{4pt}
\resizebox{0.8\linewidth}{!}{%
\begin{tabular}{@{}lcccccc@{}}
\toprule
 & Clean & Clutter & Texture & Height & Light & All \\
\midrule
Fine-tune & 75.0 & 50.0 & 68.4 & 69.4 & 74.4 & 40.0 \\
\quad cost & -- & \textbf{$-$25} & $-7$ & $-6$ & $-1$ & \textbf{$-$35} \\
\method & 79.8 & 70.5 & 74.6 & 73.1 & 77.1 & 61.5 \\
\quad cost & -- & $-9$ & $-5$ & $-7$ & $-3$ & $-18$ \\
\bottomrule
\end{tabular}}
\end{table}

\subsection{Ablations}
\label{sec:exp:ablation}

\begin{table}[t]
\centering
\caption{\textbf{Ablations.} Each row changes one component of \method; ``+'' adds a component on top of it; $\Delta$: paired difference to \method on the same model and episodes, with 95\% CI. Bold: CI excludes zero (evaluation uncertainty only).}
\label{tab:design}
\setlength{\tabcolsep}{3pt}
\resizebox{\linewidth}{!}{%
\begin{tabular}{@{}lc@{}}
\toprule
Variant & $\Delta$ \\
\midrule
\multicolumn{2}{@{}l}{\emph{\dmz: design choices}} \\
Larger intervened area, $q\in[0.6,0.9]$ (default $[0.4,0.8]$) & $-0.7$ \ci{$-3.9$}{2.7} \\
+ 6k external real-robot frames as content & $-1.1$ \ci{$-4.1$}{1.9} \\
+ high-attribution objects of other scenes as distractors & $+0.6$ \ci{$-2.6$}{3.8} \\
Two counterfactuals per clean sample ($1.6\times$ time) & $+1.0$ \ci{$-2.2$}{4.1} \\
Attribution precomputed by a trained \method model & $+0.5$ \ci{$-2.7$}{3.6} \\
+ clean/counterfactual feature consistency loss & $-0.3$ \ci{$-3.6$}{2.8} \\
+ standard augmentation & $-1.4$ \ci{$-4.6$}{2.0} \\
\midrule
\multicolumn{2}{@{}l}{\emph{\pifive: where to intervene and with what}} \\
Random placement (uniform attribution) & \textbf{$-$7.7} \ci{$-11.0$}{$-4.3$} \\
Encoder FullGrad as attribution & \textbf{$-$7.0} \ci{$-10.3$}{$-3.7$} \\
Interventions on the head camera only & \textbf{$-$4.4} \ci{$-7.6$}{$-1.0$} \\
In-batch content instead of the memory bank & \textbf{$-$3.5} \ci{$-6.8$}{$-0.2$} \\
\bottomrule
\end{tabular}}
\end{table}

\paragraph{Robustness to design choices.}
On \dmz, \method is insensitive to its intervention design (\cref{tab:design}, top): neither a larger intervened area, external real-robot frames, pasted distractor objects nor a second counterfactual per sample helps, so \method needs no resources beyond its data.
Attribution precomputed by a trained \method model is no better than the online one, consistent with the stochastic masks and the clean anchor absorbing its errors.
More steps do not close the gap: fine-tuned \pifive stays at 45--48\% from 10k to 20k steps.

\input{fig/analysis}

\paragraph{Attribution-guided and random placement.}
On \dmz, replacing the attribution by uniform noise, with identical mask statistics and all else unchanged, lowers success by 9.7 points (CI [$-12.9$, $-6.2$]): random placement already gives more than half of the gain, and the attribution the rest.
Both parts of the counterfactual are needed: without the shared relighting, attribution-guided content gives +2.0 over fine-tuning (CI [$-1.4$, 5.3]), and relighting alone +2.8 (CI [$-0.4$, 5.7]).
On \pifive, random placement and encoder FullGrad, which ranks relevant above background patches far better than the action-loss attribution (AUROC 0.86 \vs 0.66), are 7.7 and 7.0 points below \method (\cref{tab:design}).
The difference is not explained by protecting task-relevant pixels: FullGrad masks overwrite fewer of them (18\% \vs 27\%).
Restricting the interventions to the head camera, where the masks avoid relevant pixels best (\cref{sec:exp:analysis}), costs 4.4 points: the wrist views benefit.

\paragraph{Intervention diversity.}
On \pifive, the gain over compute-matched fine-tuning grows with the number of frames the content can come from (\cref{fig:analysis}a): with in-batch content it is +6.0 at 4 clean samples per GPU (3 candidate frames per image) and +8.7 at 16 (15 candidates), and the memory bank raises it to +12.2 at identical batch and compute (\cref{tab:design}).
The memory-bank control points to intervention diversity, not the number of clean samples, as the limit at small per-device batches.

\subsection{What Does the Policy Learn?}
\label{sec:exp:analysis}

\paragraph{Response to replaced regions.}
To test \cref{eq:invariance} directly, we replace the lowest- or highest-attribution regions of clean frames, ranked by the \emph{fine-tuned} model (the conservative choice for the other models), with frames of RoboTwin randomized scenes, which no model is trained on, and measure the change of the predicted action chunk under fixed sampling noise (\cref{fig:analysis}b).
With 40\% of each image replaced, the fine-tuned model's action changes by 0.048 (RMS, normalized actions) under low- and 0.128 under high-attribution replacement; \method's changes by 0.011, below the variation between two sampling-noise draws (0.017), and 0.081, so the ratio of the two grows from 2.7 to 7.4.
The high-attribution response thus also decreases, but by 37\%, against 77\% for the low-attribution one.
RoboSaGA, Random Overlay and random placement suppress both responses (0.008 / 0.025, 0.007 / 0.037 and 0.010 / 0.022), consistent with policies that rely less on the image; Random Overlay even responds less than \method to low-attribution replacement, so these offline responses do not order the methods by success.

\paragraph{Where does the invariance arise?}
Following the same replacements through the network (\cref{fig:analysis}c,d) shows that no \pifive model becomes invariant in its visual representation: the SigLIP output changes by 61--86\% for every model, nearly as much under low- as under high-attribution replacement, and by 49--75\% even on the tokens of patches that were not replaced.
The two cases separate only where the action expert reads the VLM: at the first expert layer, \method's response to low-attribution replacement is half that of fine-tuning (0.019 \vs 0.036), while it still responds to high-attribution replacement (0.050 \vs 0.074).
Random placement suppresses both (0.019 / 0.028), consistent with its 7.7-point deficit (\cref{tab:design}); as for the frozen backbone of \groot, \method changes how the policy reads its features rather than the features themselves.

\paragraph{Ground-truth regions.}
Because these regions are defined by a model's attribution, we repeat the test with regions from the simulator's segmentation on 200 clean frames from unseen scene seeds. We replace the same number of background (table, walls, floor) or relevant (objects, grippers) patches, about 15\% of each image. The fine-tuned model's action changes by 0.022 and 0.060, and \method's by 0.011 and 0.035, both lower (paired 95\% CIs exclude zero). The ratio of the two grows only from 2.7 to 3.2, so the larger ratios under attribution-defined regions should not be read as selectivity for task-relevant content.
On these frames, single-draw loss attribution, as used in training, ranks relevant above background patches with a per-image AUROC of 0.66 for \method (0.63 fine-tuned, 0.58 before fine-tuning), without drift over training.
On the head camera, the masks overwrite three times fewer relevant pixels than random masks of the same statistics (8\% \vs 25\%); on the wrist cameras they do not differ from random.

\subsection{Real-Robot Experiments}
\label{sec:exp:real}

\begin{figure}[t]
\centering
\includegraphics[width=0.8\linewidth]{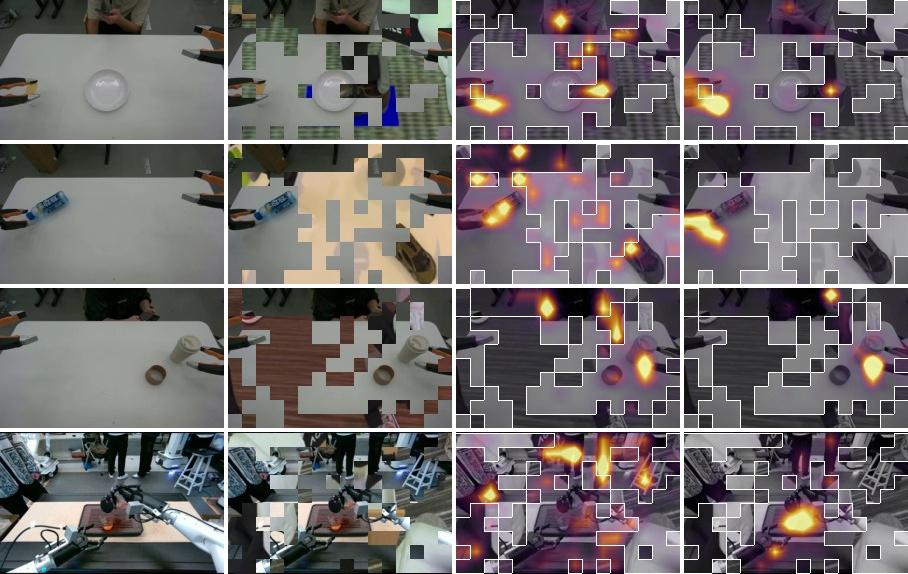}\\[1pt]
{\scriptsize\makebox[0.2\linewidth]{clean}\makebox[0.2\linewidth]{perturbed}\makebox[0.2\linewidth]{Fine-tune}\makebox[0.2\linewidth]{\method}}
\caption{\textbf{Attribution on perturbed real-robot frames} (\pifive, head camera; one selected training frame per task, from top: pick-and-place, standing a bottle upright, inserting a cup into its holder, tea pouring).
The 40\% of patches with the lowest attribution of the fine-tuned model are replaced with frames of RoboTwin randomized scenes (white outlines); the heat maps show each model's own action-loss attribution on the perturbed frame, normalized per map.}
\label{fig:realinv}
\end{figure}

To test whether the effect carries over from simulation, we fine-tune \pifive with and without \method on teleoperated demonstrations of a bimanual mobile manipulator with a head and two wrist cameras: pick-and-place with all 1{,}919 available episodes, standing a bottle upright and inserting a cup into its holder with 500 episodes each, and tea pouring with 539 episodes.
All runs use 30k steps and the hyperparameters above, except on pick-and-place, where \method draws its content from the batch and the fine-tuned baseline uses 256 instead of 128 clean samples per step (compute-matched).

\paragraph{Offline invariance.}
We repeat the analysis of \cref{sec:exp:analysis} on training frames of each task (\cref{tab:realinv}, \cref{fig:realinv}).
\method reduces the response to replacing the 40\% of patches with the lowest attribution by a factor of 2.9--3.5 and keeps a clear response to high-attribution regions, so the ratio of the two grows on every task. The high-attribution response changes by $-$12\% to $+$13\% (it decreases on cup insertion and tea pouring), far less than the low-attribution one.
Fit to the clean demonstrations changes by at most 0.001, and the ordering holds at every replaced fraction from 10\% to 60\% and with frames of an unrelated real-robot dataset as replacement content, where the reduction is 2.4--3.8$\times$.
These are training frames, and the regions come from the fine-tuned model's attribution, so these ratios do not establish relevance independently of the attribution.

\input{fig/rollout_main}

\begin{table}[t]
\centering
\footnotesize
\setlength{\tabcolsep}{3.2pt}
\caption{\textbf{Response to replaced regions on real-robot frames} (\pifive, 96 frames per task).
Low/High: RMS change of the predicted action chunk (normalized actions) when the 40\% of patches with the lowest / highest attribution of the fine-tuned model are replaced with RoboTwin randomized frames (standard error $\le$0.006 / $\le$0.020); ratios from unrounded values.
Noise: change between two sampling-noise draws; Fit: error to the demonstrated chunk; both on clean frames.}
\label{tab:realinv}
\begin{tabular}{@{}llccccc@{}}
\toprule
Task & Model & Low\,$\downarrow$ & High & High/Low\,$\uparrow$ & Noise & Fit \\
\midrule
Pick-and-place & Fine-tune & 0.068 & 0.186 & 2.7 & 0.008 & 0.011 \\
\,(1{,}919 episodes) & \method & \textbf{0.021} & 0.204 & \textbf{9.9} & 0.010 & 0.012 \\
\midrule
Bottle upright & Fine-tune & 0.036 & 0.219 & 6.1 & 0.007 & 0.009 \\
\,(500 episodes) & \method & \textbf{0.011} & 0.248 & \textbf{21.6} & 0.006 & 0.008 \\
\midrule
Cup into holder & Fine-tune & 0.040 & 0.275 & 6.9 & 0.006 & 0.010 \\
\,(500 episodes) & \method & \textbf{0.014} & 0.268 & \textbf{19.3} & 0.006 & 0.009 \\
\midrule
Tea pouring & Fine-tune & 0.069 & 0.212 & 3.0 & 0.010 & 0.013 \\
\,(539 episodes) & \method & \textbf{0.020} & 0.186 & \textbf{9.5} & 0.009 & 0.012 \\
\bottomrule
\end{tabular}
\end{table}

\paragraph{Closed-loop trials.}
\Cref{tab:realcl} reports paired closed-loop trials of the fine-tuned policy and \method on the robot: both models start from the same object placements and initial states, in the training scene (clean) and with unseen objects added to the table, with the target object unchanged.
In clean scenes both policies succeed in most trials (81.3--100\%), and \method is at least as successful on every task.
With unseen objects, the fine-tuned policy's success drops on every task, to 5.6--70.8\%, while \method keeps 86.1--100\% on pick-and-place, bottle upright and tea pouring.
The gain is smallest on inserting a cup into its holder (41.7\% to 58.3\%), the task with the lowest clean success, where \method also loses 27.1 points with unseen objects.
On average, \method raises success by 46.6 points with unseen objects but by 6.4 in clean scenes: the gain appears where the scene contains content that the demonstrations never showed, while clean success is maintained, consistent with robustness to such content rather than a general improvement.
The gain with unseen objects has a 95\% CI of [36.7, 56.4] (bootstrap over trials within each setting), and \method's average is 87.5\% instead of 88.0\% if partial trials count as failures.

\paragraph{Attribution during rollouts.}
\Cref{fig:rolloutmain} compares one pick-and-place rollout of each policy, at matched gripper positions.
In both views \method's attribution stays on the chips and its gripper, while the fine-tuned policy's spreads over the background as it hovers with its fingers around the sausage next to the chips.
Over all recorded rollouts, 27\% \vs 18\% of the head-camera and 37\% \vs 19\% of the right-wrist attribution of fine-tuning \vs \method lies off the table.

\begin{table}[t]
\centering
\footnotesize
\setlength{\tabcolsep}{3.5pt}
\caption{\textbf{Closed-loop success rate (\%) on the robot} (\pifive, paired trials; unseen objects: distractor objects absent from all demonstrations added to the table). Trials per cell: 18 for pick-and-place and tea pouring, 24 for bottle upright and cup into holder. A partially completed trial counts as 0.5. Average: unweighted mean over the five task settings.}
\label{tab:realcl}
\begin{tabular}{@{}lcccc@{}}
\toprule
 & \multicolumn{2}{c}{Clean} & \multicolumn{2}{c}{Unseen objects} \\
\cmidrule(lr){2-3}\cmidrule(l){4-5}
Task & Fine-tune & \method & Fine-tune & \method \\
\midrule
Pick-and-place, chips & 83.3 & \textbf{100.0} & 5.6 & \textbf{100.0} \\
Pick-and-place, cup & \textbf{100.0} & \textbf{100.0} & 33.3 & \textbf{100.0} \\
Bottle upright & 91.7 & \textbf{100.0} & 70.8 & \textbf{95.8} \\
Cup into holder & 81.3 & \textbf{85.4} & 41.7 & \textbf{58.3} \\
Tea pouring & 88.9 & \textbf{91.7} & 55.6 & \textbf{86.1} \\
\midrule
Average & 89.0 & \textbf{95.4} & 41.4 & \textbf{88.0} \\
\bottomrule
\end{tabular}
\end{table}

%% file: fig/analysis.tex
\begin{figure}[t]
\centering
\definecolor{ovl}{HTML}{E69F00}
\pgfplotsset{ana/.style={
  width=0.58\linewidth, height=0.5\linewidth, tick label style={font=\tiny}, label style={font=\scriptsize},
  title style={font=\scriptsize, yshift=-3pt}, grid=major, grid style={gray!15},
  legend style={font=\tiny, draw=none, fill=white, fill opacity=0.85, text opacity=1}, legend cell align=left}}
\begin{tikzpicture}
\begin{axis}[ana, title={(a) Gain vs.\ diversity (\pifive)}, xlabel={source frames per image}, ylabel={$\Delta$ success (pts)}, ylabel style={yshift=-4pt},
    xmode=log, xmin=1.5, xmax=5000, ymin=0, ymax=20, log basis x=10]
  \addplot[cvprblue, thick, mark=*, mark size=1.4pt,
      error bars/.cd, y dir=both, y explicit, error bar style={cvprblue!70}]
    table[x=pool, y=gain, y error plus expr=\thisrow{hi}-\thisrow{gain}, y error minus expr=\thisrow{gain}-\thisrow{lo}] {data/content_pool.dat};
  \node[font=\tiny, anchor=west] at (axis cs:3.6,2.6) {4/GPU};
  \node[font=\tiny, anchor=west] at (axis cs:18,10.3) {16/GPU};
  \node[font=\tiny, anchor=east] at (axis cs:1550,13.8) {bank};
\end{axis}
\end{tikzpicture}\hfill
\begin{tikzpicture}
\begin{axis}[ana, title={(b) Action change}, xlabel={fraction replaced}, ylabel={RMS change}, ylabel style={yshift=-4pt},
    xmin=0, xmax=0.65, ymin=0, ymax=0.24, unbounded coords=jump,
    legend style={font=\fontsize{4}{4.5}\selectfont, inner sep=0.5pt, row sep=-1.2pt, nodes={inner sep=0.8pt}, at={(0.01,0.99)}, anchor=north west}, legend image code/.code={\draw[#1] (0cm,0cm) -- (0.22cm,0cm);}]
  \fill[gray!12] (axis cs:0,0) rectangle (axis cs:0.65,0.018);
  \addplot[gray, thick, mark=o, mark size=1.0pt] table[x=frac, y=base_b128_irr] {data/invariance.dat};
  \addplot[gray, thick, dashed, mark=o, mark size=1.0pt, forget plot] table[x=frac, y=base_b128_rel] {data/invariance.dat};
  \addplot[cvprblue, thick, mark=*, mark size=1.0pt] table[x=frac, y=sgcr_bank_irr] {data/invariance.dat};
  \addplot[cvprblue, thick, dashed, mark=*, mark size=1.0pt, forget plot] table[x=frac, y=sgcr_bank_rel] {data/invariance.dat};
  \addplot[cvprblue!40, thick, mark=square*, mark size=0.9pt] table[x=frac, y=sgcr_randmask_irr] {data/invariance.dat};
  \addplot[cvprblue!40, thick, dashed, mark=square*, mark size=0.9pt, forget plot] table[x=frac, y=sgcr_randmask_rel] {data/invariance.dat};
  \addplot[ovl, thick, mark=diamond*, mark size=1.1pt] table[x=frac, y=overlay_irr] {data/invariance.dat};
  \addplot[ovl, thick, dashed, mark=diamond*, mark size=1.1pt, forget plot] table[x=frac, y=overlay_rel] {data/invariance.dat};
  \addplot[BrickRed, thick, mark=triangle*, mark size=1.1pt] table[x=frac, y=robosaga_irr] {data/invariance.dat};
  \addplot[BrickRed, thick, dashed, mark=triangle*, mark size=1.1pt, forget plot] table[x=frac, y=robosaga_rel] {data/invariance.dat};
  \legend{Fine-tune, \method, \method (random placement), Random Overlay, RoboSaGA}
\end{axis}
\end{tikzpicture}
\par\vspace{1mm}
\pgfplotsset{lay/.style={scale only axis, width=92.54pt, height=73.57pt,
  tick label style={font=\tiny}, label style={font=\scriptsize}, title style={font=\scriptsize, yshift=-3pt}, grid=major, grid style={gray!15},
  xmin=-1, xmax=64, xtick={13.5,36.5,54.5}, xticklabels={SigLIP, VLM, expert}, xtick style={draw=none},
  extra x ticks={27.5,45.5}, extra x tick labels={}, extra x tick style={grid=major, major grid style={black!50}}, ylabel style={yshift=-4pt}}}
\makebox[\linewidth][l]{\hspace*{22.84pt}%
\begin{tikzpicture}[trim axis left, trim axis right]
\begin{axis}[lay, title={(c) Low-attribution replaced}, ylabel={relative change}, ymode=log, ymin=0.007, ymax=1.3,
    legend cell align=left, legend style={font=\fontsize{4}{4.5}\selectfont, draw=none, fill=white, fill opacity=0.85, text opacity=1, inner sep=0.5pt, row sep=-1.2pt, nodes={inner sep=0.8pt}, at={(0.01,0.01)}, anchor=south west}, legend image code/.code={\draw[#1] (0cm,0cm) -- (0.22cm,0cm);}]
  \addplot[gray, thick] table[x=x, y=ft_low] {data/layer_invariance.dat};
  \addplot[ovl, thick] table[x=x, y=overlay_low] {data/layer_invariance.dat};
  \addplot[BrickRed, thick] table[x=x, y=robosaga_low] {data/layer_invariance.dat};
  \addplot[cvprblue!40, thick] table[x=x, y=rand_low] {data/layer_invariance.dat};
  \addplot[cvprblue, thick] table[x=x, y=sgcr_low] {data/layer_invariance.dat};
  \legend{Fine-tune, Random Overlay, RoboSaGA, \method (random placement), \method}
\end{axis}
\end{tikzpicture}%
\hspace*{28.46pt}%
\begin{tikzpicture}[trim axis left, trim axis right]
\begin{axis}[lay, title={(d) Selectivity (high / low)}, ylabel={ratio}, ymin=0.8, ymax=4.2,
    legend pos=north west, legend cell align=left, legend style={font=\fontsize{4}{4.5}\selectfont, draw=none, fill=white, fill opacity=0.85, text opacity=1, inner sep=0.5pt, row sep=-1.2pt, nodes={inner sep=0.8pt}, at={(0.01,0.99)}, anchor=north west}, legend image code/.code={\draw[#1] (0cm,0cm) -- (0.22cm,0cm);}]
  \addplot[gray, thick] table[x=x, y=ft_sel] {data/layer_invariance.dat};
  \addplot[ovl, thick] table[x=x, y=overlay_sel] {data/layer_invariance.dat};
  \addplot[BrickRed, thick] table[x=x, y=robosaga_sel] {data/layer_invariance.dat};
  \addplot[cvprblue!40, thick] table[x=x, y=rand_sel] {data/layer_invariance.dat};
  \addplot[cvprblue, thick] table[x=x, y=sgcr_sel] {data/layer_invariance.dat};
  \legend{Fine-tune, Random Overlay, RoboSaGA, \method (random placement), \method}
\end{axis}
\end{tikzpicture}}
\vspace{-2mm}
\caption{\textbf{Analysis} (\pifive).
(a) \method's gain over compute-matched fine-tuning grows with the number of frames that intervention content can be drawn from (95\% CIs); the left two points use in-batch content and differ in the per-device batch, the right one uses the memory bank at the batch of the middle one.
(b) Change of the predicted action chunk when the image regions with the lowest (solid lines) or highest (dashed lines) attribution of the fine-tuned model are replaced by frames of RoboTwin randomized scenes (shaded: sampling-noise scale).
(c) Relative change of every layer's hidden states when the lowest-attribution 40\% are replaced (image tokens in SigLIP and the VLM, action tokens in the action expert); (d) its ratio under highest- to lowest-attribution replacement.}
\label{fig:analysis}
\end{figure}

%% file: fig/rollout_main.tex
\begin{figure}[t]
\centering
\begin{tikzpicture}[lab/.style={rotate=90, font=\fontsize{4.5}{5}\selectfont, anchor=south, inner sep=1.5pt}]
\node[anchor=north west, inner sep=0] (im) at (0,0) {\includegraphics[width=0.9\linewidth]{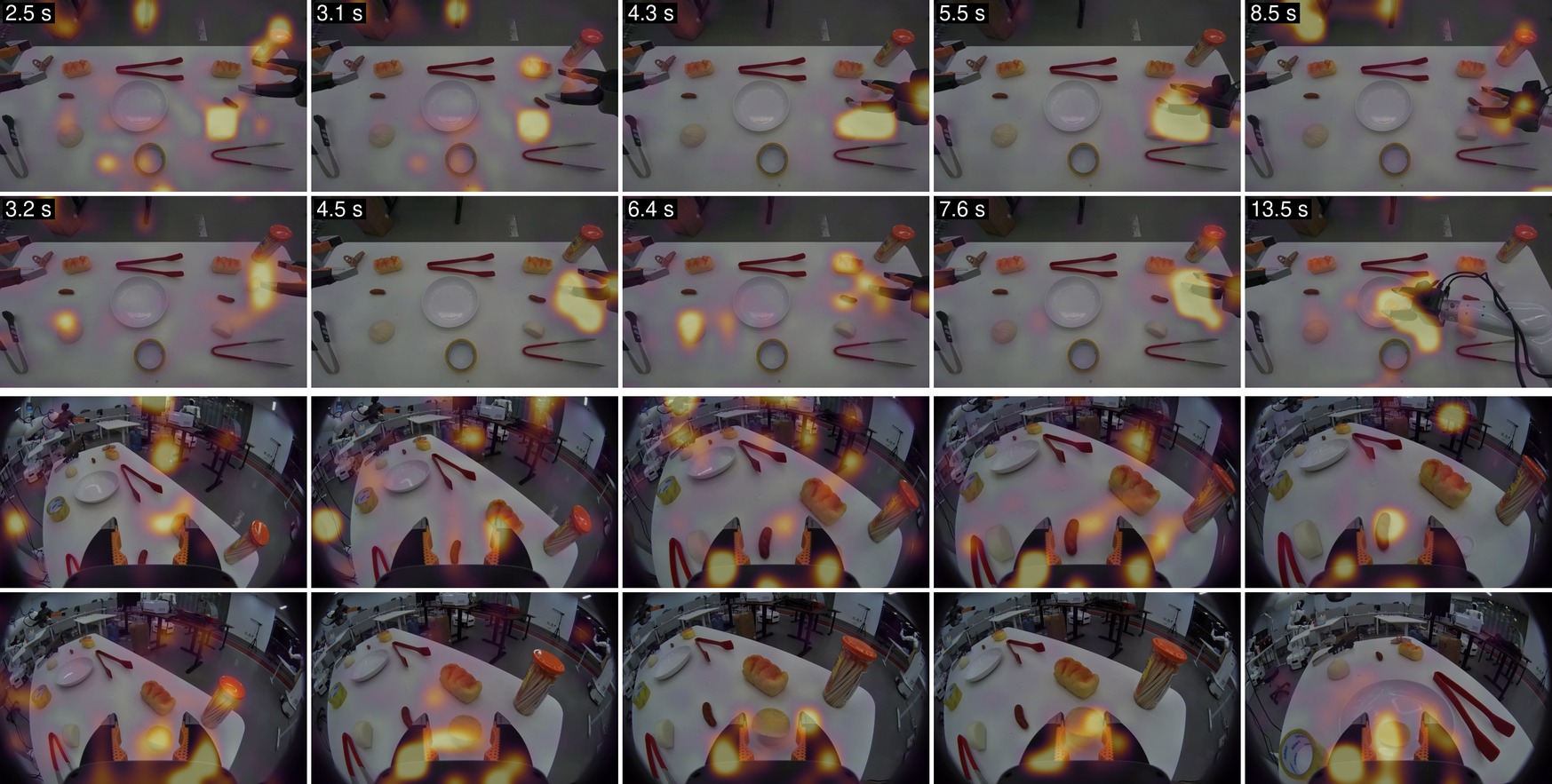}};
\foreach \f/\t in {0.122/Fine-tune, 0.372/\method, 0.628/Fine-tune, 0.878/\method}
  \node[lab] at ($(im.north west)!\f!(im.south west)$) {\t};
\end{tikzpicture}
\vspace{-1mm}
\caption{\textbf{Attribution during closed-loop pick-and-place} (\pifive, objects at the same places; best viewed zoomed in).
Both policies were trained only on clean scenes with one object and a plate on the table (\cref{fig:realinv}, top row); all other objects were added for the test.
Rows: head camera (top two) and right-wrist camera (bottom two). Columns pair frames at similar gripper positions, not equal times (seconds since the start).}
\label{fig:rolloutmain}
\end{figure}

%% file: sec/5_conclusion.tex
\section{Limitations and Conclusion}
\label{sec:conclusion}

\paragraph{Limitations.}
\method intervenes in image space and cannot emulate geometric shifts (\cref{tab:factors}); its attribution reflects what the policy uses, not what the task requires, so the right invariance is encouraged, not guaranteed.
Offline invariance need not yield closed-loop success: on cup insertion \method still loses 27 points with unseen objects (\cref{tab:realcl}).

\paragraph{Conclusion.}
\method places interventions by the policy's own action-loss attribution and fills them with training-data content, improving robustness across three VLAs and on a real robot at no extra data, model or inference cost.